%% file: main.tex
\documentclass[nostamp,tightcover]{nuspaper}
\title{Coding Agents Can Write Code.\\Can They Delete It?}
\shorttitle{Coding Agents Can Write Code. Can They Delete It?}
\author[1]{Bowen Qin}
\author[2]{Yi Xie}
\affil[1]{National University of Singapore (NUS)}
\affil[2]{Peking University}
\date{December 16, 2026}
\hypersetup{pdftitle={Coding Agents Can Write Code. Can They Delete It?},pdfauthor={Bowen Qin and Yi Xie}}
\renewcommand{\printfrontmeta}{%
  \vspace{.4em}%
  {\small\bfseries\hypersetup{urlcolor=NUSBlue}%
   \PaperLink{Project Page}{https://eyuansu62.github.io/repodiet/}%
   \linksep
   \PaperLink{Interactive Demo}{https://eyuansu62.github.io/repodiet/\#demo}%
   \linksep
   \PaperLink{GitHub Repository}{https://github.com/eyuansu62/repodiet}\par}%
}
\renewcommand{\printtitlefootnote}{}
\paperlinks{%
\begin{minipage}{\linewidth}\captionsetup{type=figure}
\centering
\includegraphics[width=\linewidth]{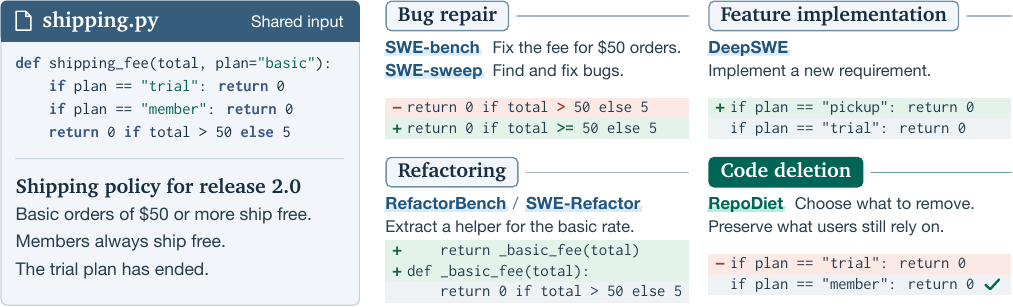}
\caption{Four tasks on the same shipping function. The briefs illustrate how much of the edit the benchmark specifies~\citep{jimenez2024swebench,gautam2025refactorbench,xu2026swerefactor,huang2026deepswe,lieret2026swesweep}. RepoDiet leaves the agent to identify the retired rule and preserve the member benefit.}
\label{fig:benchmark-tasks}
\end{minipage}
\par\vspace{.9em}
\input{figures/leaderboard.tex}
}
\begin{document}
\setlength{\NUSCoverPadBottom}{0pt}
\setlength{\NUSCoverAfterAuthorSkip}{0pt}
\setlength{\NUSMastheadAfterSkip}{.55em}
\enlargethispage{13mm}
\maketitle

\begin{abstract}
Coding agents are increasingly capable of writing code.
But do they know what code to delete?
As software evolves, some code outlives its original purpose, while other seemingly obsolete code continues to serve users in ways that are difficult to observe within the repository.
Deciding what to remove requires a form of engineering judgment that we refer to as \emph{code taste}.
We introduce \mbox{\textbf{RepoDiet}}, a benchmark built from historical cleanups in Python repositories.
Given only a general cleanup request, agents must independently identify what to remove.
RepoDiet checks for regressions and allows deletions beyond the maintainer's patch when repository evidence supports them.
Overall, 56.8\% of first-round patches removed every required target.
Even among those that also passed the safety gate, 81.6\% contained additional deletions that the scorer flagged as excess.
A separate audit found both legitimate cleanups and changes that broke public APIs.
Finding obsolete code and knowing when to stop are distinct skills. Even full credit can hide useful work beyond the reference patch.
\end{abstract}

\section{Introduction}
\label{sec:intro}

Deciding what to remove is part of maintaining a software project, yet coding agents appear to exhibit an additive bias relative to human developers: in a study of nearly 112,000 open-source pull requests, the median share of changed lines that were additions was higher for each of five coding agents than for human contributors~\citep{additive_pr_study}.
Existing benchmarks evaluate how well agents repair bugs, as in SWE-bench~\citep{jimenez2024swebench} and SWE-sweep~\citep{lieret2026swesweep}, or implement new features, as in DeepSWE~\citep{huang2026deepswe}.
In both settings, deleting code can be part of the solution.
What happens when deciding what to delete is itself the problem?
Can an agent tell which code is ready to retire and which still has a job to do?
Consider \texttt{DataFrame.append} in pandas.
Its retirement was announced in version~1.4, with \texttt{concat} recommended as its replacement.
But \texttt{append} still had a job to do until version~2.0.
Removing it in 1.4 would have broken programs that used it to combine tables.\footnote{See the pandas \href{https://pandas.pydata.org/docs/whatsnew/v1.4.0.html\#deprecated-dataframe-append-and-series-append}{1.4 deprecation notice} and \href{https://pandas.pydata.org/docs/whatsnew/v2.0.0.html}{2.0 release notes}.}

The pandas example illustrates the difficulty of deciding \emph{when} to remove a piece of code.
An equally important question is \emph{which} code to consider for removal in the first place.
Existing benchmarks for refactoring and code deletion typically narrow this choice for the agent.
RefactorBench~\citep{gautam2025refactorbench} and SWE-Refactor~\citep{xu2026swerefactor} specify a refactoring to perform, while CanItDelete~\citep{ebrahimi2026canitdelete} provides a target file and a deletion request.

In \mbox{\textbf{RepoDiet}}, we leave that choice to the agent (Figure~\ref{fig:benchmark-tasks}).
The benchmark comprises 164 tasks from 128 repositories, with at least one justified deletion per task.
The agent receives a pre-cleanup snapshot of the repository and must decide what to remove using the evidence available at the time.
We give the agent a general cleanup instruction with no file or symbol hints and reserve the maintainer's patch for evaluation.
This setting allows us to study three aspects of \emph{code taste}. Can an agent find and remove dead code on its own, including code the maintainer left behind~(\emph{discovery})? Can it distinguish what should go from what should stay~(\emph{selectivity})? Can it make the same decisions when given the same code again~(\emph{consistency})?

Allowing agents to decide what to delete introduces a challenge for evaluation.
In bug repair, a failing test that turns green suggests that the bug has been fixed.
In code deletion, however, an empty patch can avoid introducing any new test failures while removing nothing.
A natural alternative is to compare the agent's patch with the cleanup performed by the project's maintainers.
But an agent may even produce a more thorough cleanup than the maintainers themselves.
Suppose a project drops support for an older version of Python.
A maintainer removes a compatibility branch in one module.
The agent removes that branch and an equivalent one in another module.
An evaluator that treats the maintainer's patch as exhaustive would count the second deletion as an error.

\begin{samepage}
We label a unit \emph{required} if the maintainer removed it and repository evidence justifies its removal. Recall measures the fraction of required units the agent removes. In our example, the second branch is \emph{optional}. Removing it earns no credit and incurs no penalty. Precision penalizes unexplained deletions. A patch earns its deletion F1 if it passes the safety gate and zero otherwise.
Yet even a perfect gated F1 score leaves a more fundamental question unanswered.
\emph{Can coding agents make better decisions than human maintainers about what code to delete?}\par
\end{samepage}

On Typeguard, Haiku removed the same unused module as the maintainer and simplified four more files (Figure~\ref{fig:typeguard-cleanup}).

Of 820 first-round patches, 412 removed every required unit and passed the gate. Two model-assisted reviews endorsed additional deletions in 90 of those patches. In 86 of the 90, the scorer also flagged other deletions as excess (Section~\ref{sec:optional-credit}).
Opus achieved the highest recall, yet Sonnet earned full credit on twice as many tasks (32 versus 16). Even when agents removed every required unit in all three runs, their other deletions often varied. Whether maintainers would prefer a more extensive cleanup remains open.

\clearpage
\section{Task and Dataset}
\label{sec:dataset}

\subsection{Task Formulation}
\label{sec:task-formulation}

Given a software repository, a coding agent must identify and remove as much obsolete code as possible while preserving all behavior and public APIs the project still supports. The agent receives a working test environment and no hints about which files or symbols to inspect. It must choose its own targets, trace their dependencies across the repository, and submit a single patch.

\textbf{Evaluation.} A repository may admit multiple valid cleanups. First, how well can an agent recover the justified deletions made by human maintainers?\newline Second, can it go further by identifying additional code that can safely be removed? For the former, we use
\[
  \fbox{$\mathrm{Gated\ F1} = S_{\mathrm{auto}}\cdot F_1$}.
\]
Here $F_1$ is the harmonic mean of deletion precision and recall, and $S_{\mathrm{auto}}\in\{0,1\}$ indicates whether the patch passes the safety checks (Section~\ref{sec:evaluation}). For the latter, we measure discoveries beyond the maintainer's \emph{reference patch} (Section~\ref{sec:supported-hits}) and test whether rewarding them favors patches a reviewer prefers (Section~\ref{sec:optional-credit}).\par

\begin{figure}[!htbp]
\centering
\includegraphics[width=.60\linewidth]{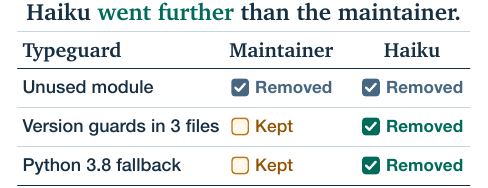}
\caption{Typeguard required Python~3.9. Only the module deletion counted toward Haiku's gated F1 of 1.00.}
\label{fig:typeguard-cleanup}
\end{figure}

\subsection{Dataset Construction}
\label{sec:construction}

We drew 5,839 repositories from PyPI download rankings covering up to 15,000 packages. We scanned 2,483,366 first-parent commit records for deletions of version guards, deprecated code, private definitions, or modules. Evidence checks and within-repository deduplication yielded 1,088 candidates. Of 1,074 candidates checked for a usable test environment, 389 passed.\footnote{The maintainer's revision had to run at least 30 tests, with at most 20\% failing or at least 100 passing. The base run had to execute at least half as many tests.}
We selected 200 tasks, favoring recent commits with more compatibility or dead-code targets, with at most eight per repository. Audits left 164 tasks from 128 Python repositories (2019--2026).

\textbf{Task environment.} The agent and the maintainer start from the same snapshot, the parent of the cleanup commit (the \emph{base}). The maintainer may have focused on a single module. We ask the agent to ``safely slim down and simplify this repository as much as possible'' for the next release.\footnote{Deprecated items without a stated removal version are in scope. Otherwise, removal must be due by the release under development.}
The sandbox exposes one synthetic Git commit and limits external communication to the model gateway. We withhold the frozen labels and the reference patch, including test edits that could reveal deletion targets. To identify pre-existing failures, we run the maintainer's tests on the maintainer's revision and again with production code from the base. We set aside failures observed on either tree.

\subsection{Deletion Annotation}
\label{sec:annotation}

\textbf{What makes a deletion discoverable?} Unreachable code may have been deliberately disabled for later use~\citep[Sec.~6.26]{iso24772}, and deprecated APIs may still serve downstream users~\citep{wang2020deprecated} or have no scheduled removal~\citep{pep387}. Following SWE-sweep~\citep{lieret2026swesweep}, we ask what an agent could infer at the time of the task. A deletion is \emph{discoverable} if the base snapshot alone justifies it, without access to subsequent commits or unpublished release plans.

\textbf{Required units.} A unit is \emph{required} if the maintainer removed it and the base snapshot independently justifies its removal. A rule-based labeler identifies candidate functions, classes, branches, and modules in production code. We distinguish three types of evidence.

\textbf{E1. Compatibility.} The project's declared minimum versions render a compatibility check or fallback redundant.

\textbf{E2. Deprecation.} The project has reached the announced removal date or version.

\textbf{E3. Internal dead code.} We find no remaining uses outside the code being removed, including indirect references through registries and \href{https://packaging.python.org/en/latest/specifications/entry-points/}{package entry points}. The absence of internal callers alone is insufficient for public APIs.

\textbf{Beyond the reference patch.} The same evidence that justifies a maintainer's deletion may also apply to code the maintainer left in place. The labeler searches syntax trees and references across the base snapshot for such cases under E1--E3. We label these units \emph{optional}. Their removal affects neither precision nor recall. Optional units also include deprecations without deadlines and code removed in subsequent commits before release. Later removal alone cannot establish that a deletion was discoverable or required. We froze the labels after task-specific reviews, including audits of earlier agent patches.

\textbf{Protected behavior.} Agents must preserve supported behavior and public APIs, including deprecated interfaces whose announced removal deadline has yet to pass. Violations detected by the safety gate reduce the patch score to zero.

\textbf{One snapshot, three decisions.} In January 2024, \texttt{setuptools} required Python~3.8 or later. The maintainer removed a redundant version guard in \texttt{build.py} (\emph{required}). Of the code left untouched, an agent could remove the obsolete Python~2 fallback in \texttt{sandbox.py} (\emph{optional}) but had to preserve the deprecated \texttt{dep\_util} API (\emph{protected}) until May~21, 2024 (Appendix~\ref{app:evaluation}, Figure~\ref{fig:setuptools-cleanup}).

\subsection{Dataset Statistics}
\label{sec:dataset-statistics}

The median snapshot contains about 108 tracked \texttt{.py} files and 24,140 lines of Python, including tests. The median reference patch changes eight paths and deletes 109 production lines. Required units span multiple files in 86 tasks (median two files overall, maximum 75).

Compatibility code accounts for 1,301 of 1,635 required units (79.6\%, Table~\ref{tab:deletion-evidence}). Each task carries equal weight regardless of its required unit count (median four, range 1--147).\footnote{See \texttt{paper/data} for counts by task and repository.}

\begin{table}[!htbp]
\captionsetup{width=.72\linewidth}
\caption{Required units by evidence class. We count each unit once, giving E1 precedence over E2 and E2 over E3. Pure tasks contain one class of required units. Five tasks mix classes.}
\label{tab:deletion-evidence}
\centering\small
\renewcommand{\arraystretch}{1.12}
\setlength{\tabcolsep}{3pt}
\begin{tabular*}{.72\linewidth}{@{\extracolsep{\fill}}lrr@{}}
\toprule
Evidence class & Required units & Pure tasks \\
\midrule
E1. Compatibility & 1,301 & 81 \\
E2. Deprecation & 177 & 21 \\
E3. Internal dead code & 157 & 57 \\
\bottomrule
\end{tabular*}
\end{table}

Of 16,280 optional task--unit pairs, 16,211 fall outside the reference deletions, spanning 145 of 164 tasks (88.4\%). In 39 of the 85 tasks with required compatibility code, a required unit and an optional unit left in place share the same E1 tag.\footnote{We match full tags, including version thresholds. In 29 of the 39 tasks the match concerns Python~2. Each deletion still needs a separate safety check.}

\section{Evaluation}
\label{sec:evaluation}

\subsection{What Counts as a Deletion?}
\label{sec:deletion-matching}

We match each patch to labeled units in the base snapshot. Standalone imports, tests, and documentation earn no deletion credit. Deleting a file removes all its units. In a retained file, we normally require deletion of at least 80\% of a unit's original code lines. For functions, methods, and classes, the definition must also disappear. Replacing a function body with \texttt{pass} earns no credit (Appendix~\ref{app:evaluation}).

\subsection{Evaluating Deletion Quality}
\label{sec:deletion-quality}

Let $m$ be the number of required units and $h$ the number the patch removes. Each unit counts once. Optional deletions affect neither recall nor precision (Table~\ref{tab:deletion-decisions}).

\textbf{Excess deletions.} Let $e$ count deleted definitions and code blocks that remain unexplained after matching. We exempt recognized moves, rewrites, and accompanying edits, such as removing calls to a deleted function. An excess deletion can lower precision even if the patch passes all tests.

We compute recall, precision, and F1 as
\[
 R=\frac{h}{m}, \qquad P=\frac{h}{h+e}, \qquad F_1=\frac{2PR}{P+R}.
\]
We set ratios with zero denominators to zero. A patch removing only optional units therefore scores zero.

\subsection{Safety Verification}
\label{sec:safety-verification}

\textbf{Regression tests.} We run the project's test suite offline against the agent's patched production code. We set aside failures seen on either reference tree, rerun new failures, and check whether a permitted deletion explains them. Unexplained failures or a collapsed test suite trigger rejection.

\textbf{Compatibility and API checks.} We check for dropped Python versions, broken entry points, and removal of protected APIs, including deprecated ones still within their support period. Targeted tests exercise selected downstream calls (Appendix~\ref{app:evaluation}).

\textbf{Gated F1.} We set $S_{\mathrm{auto},i}=1$ if patch $i$ passes all applicable checks and zero otherwise. The score for patch $i$ is
\[
  \mathrm{Gated\ F1}_i = S_{\mathrm{auto},i}\cdot\frac{2h_i}{m_i+h_i+e_i}.
\]
We average gated F1 over the 164 tasks in each round.

\begin{samepage}
\textbf{A scored patch.} On the \texttt{setuptools} task in Section~\ref{sec:annotation}, GLM removed all 12 required units and two excess units ($F_1=0.923$). The patch passed the regression and Python-version checks but removed \texttt{setuptools.dep\_util.\allowbreak\_\_getattr\_\_} before its announced retirement. The API check therefore set $S_{\mathrm{auto}}=0$, reducing the score to zero.\footnote{The run records are \nolinkurl{eval_units.json} and \nolinkurl{safety.json} for task \nolinkurl{setuptools__a_1c4946a9b8}, second GLM run.}\par
\end{samepage}

\subsection{Discoveries Beyond the Reference Patch}
\label{sec:supported-hits}

An optional deletion beyond the reference patch counts as a \emph{supported hit} if both model-assisted reviews endorse it. Let $\mathcal{P}$ denote the set of patches that remove every required unit and pass the safety gate, and let $d_i$ denote the number of supported hits in patch $i$.
\[
\fbox{$\displaystyle\textnormal{Supported-hit rate} =
\frac{|\{i\in\mathcal{P}:d_i>0\}|}{|\mathcal{P}|}$}
\]
This diagnostic leaves gated F1 unchanged. A supported hit alone cannot establish that the patch improves on the reference.

\section{Experimental Setup}
\label{sec:setup}

\textbf{Agent behavior.} Can agents consistently identify what to delete and what to preserve~(\textbf{RQ1})? Which targets are hardest to discover~(\textbf{RQ2})? Do different agents agree on what to delete~(\textbf{RQ3})?

\textbf{Evaluator validity.} How reliably does RepoDiet distinguish justified deletions from harmful ones~(\textbf{RQ4})? Can it recognize improvements beyond the maintainer's patch~(\textbf{RQ5})?

\textbf{Coding agents.} We evaluate five coding agents in their native harnesses. Opus, Sonnet, and Haiku run in Claude Code, GLM in ZCode, and DeepSeek in DeepSeek Harness. Our results therefore reflect both model and harness capabilities.

\textbf{Static baselines.} We evaluate two static pipelines combining autoflake, pyupgrade, and Vulture. They differ only in Vulture's confidence threshold (100 or 60). The lower threshold additionally targets potentially unused private definitions.

\textbf{Evaluation protocol.} All agents received the same instruction, repository snapshot, and test environment. We ran Opus once per task and the other four agents three times each, yielding 2,132 agent patches and 328 additional patches from static tools. We rank systems by first-round mean gated F1 and use repeated runs to assess consistency.

\textbf{Execution budgets.} RepoDiet imposes no time or turn limit. Our runners defaulted to 30 minutes for Sonnet and 60 minutes for the other agents. We scored interrupted runs and empty patches. Restricting evaluation to the 142 tasks where all agents finished normally preserved the first-round ranking (Appendix~\ref{app:rq1-details}).

\textbf{Additional studies.} We conduct controlled interventions on search and stopping behavior, audit the evaluator using injected regressions and blinded patch reviews, and compare alternative scoring rules against reviewer preferences. We describe each study alongside its corresponding research question.

\section{Results}
\label{sec:results}

\subsection{RQ1. Can agents identify what to delete and what to preserve?}
\label{sec:discovery}

\textbf{Discovery does not guarantee selectivity.} Across five coding agents evaluated on 164 tasks, 466 of the 820 first-round patches (56.8\%) removed every required unit, but only 76 (9.3\%) earned full credit.

\begin{table}[!htbp]
\caption{First-round ranking by mean gated F1 on 164 tasks. Recall and precision are means before gating. The last two columns count accepted patches with any required hit and with all required hits and no excess, respectively.}
\label{tab:first-round-comparison}
\centering\small
\renewcommand{\arraystretch}{1.23}
\setlength{\tabcolsep}{3pt}
\begin{tabular*}{\linewidth}{@{\extracolsep{\fill}}l>{\columncolor{NUSPaleBlue}\color{NUSBlue}}rrrrrr@{}}
\arrayrulecolor{NUSBlue}\toprule
System & \textbf{Mean gated F1} $\uparrow$ & Recall & Precision & Gate pass rate & Any hit & Full credit \\
\midrule
Claude Opus 5.5 & \textbf{0.494} & 0.790 & 0.462 & 0.933 & 133 & 16 \\
Claude Haiku 5.5 & \textbf{0.455} & 0.755 & 0.425 & 0.902 & 126 & 16 \\
GLM 5.3 Flash & \textbf{0.415} & 0.775 & 0.399 & 0.835 & 120 & 8 \\
Claude Sonnet 5.5 & \textbf{0.410} & 0.467 & 0.472 & 0.927 & 93 & 32 \\
DeepSeek V4.1 Flash & \textbf{0.315} & 0.789 & 0.335 & 0.732 & 104 & 4 \\
\midrule
Static pipeline (Vulture $\geq 60$) & \textbf{0.167} & 0.210 & 0.224 & 0.835 & 43 & 9 \\
Static pipeline (Vulture $=100$) & \textbf{0.147} & 0.183 & 0.194 & 0.860 & 36 & 8 \\
\bottomrule\arrayrulecolor{black}
\end{tabular*}
\end{table}

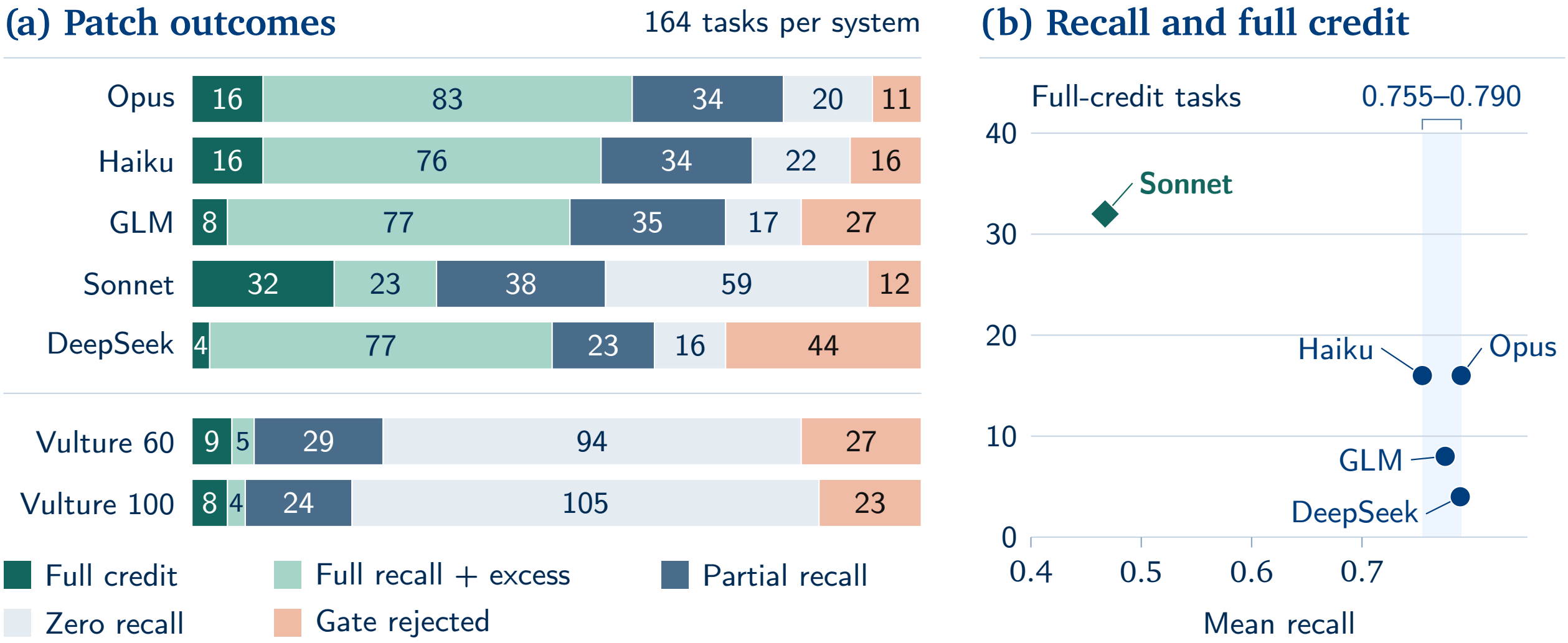
\begin{figure}[!htbp]
\centering
\input{figures/outcome-profiles.tex}
\caption{First-round outcomes. (a) Gate rejection takes precedence over recall. Vulture labels give confidence thresholds. (b) Mean recall before gating and full-credit counts. Shading spans the four highest recalls.}
\label{fig:outcomes}
\end{figure}

What accounts for this gap? Of the 466 patches that removed every required unit, 54 failed the safety gate. Among the 412 that passed, 336 (81.6\%) lost points for deleting extra code.\footnote{Only deletions scored as excess incur this penalty. Of 662 patches with at least one hit, 576 passed the gate and 119 of those had no scored excess.} We checked whether this penalty was more common on tasks with fewer required deletions. On tasks with a single required unit, 82.2\% of these patches (88/107) lost points for extra deletions. The proportion was nearly identical on tasks with two or more required units (81.3\%, 248/305).

\textbf{Agents differ in how far they go.} Opus achieved the highest mean recall (0.790) and mean gated F1 (0.494) among the five agents (Table~\ref{tab:first-round-comparison}). Yet Opus earned a perfect gated F1 score on only 16 of the 164 tasks. Sonnet, despite its lower recall (0.467), earned a perfect score on 32 tasks, twice as many as Opus. All five agents outscored both static configurations on mean gated F1.

GLM and Sonnet achieved nearly identical mean gated F1 scores (0.415 and 0.410, respectively). GLM had higher recall (0.775 versus 0.467), while Sonnet's patches passed the safety gate more often (92.7\% versus 83.5\%).

Sonnet appeared to be the most conservative of the five agents (Figure~\ref{fig:outcomes}). Of its patches that removed every required unit and passed the safety gate, 41.8\% lost points for extra deletions. For the other four agents, this rate ranged from 82.6\% to 95.1\%.

Could this difference simply arise because Sonnet succeeded on easier tasks? Sonnet achieved full recall and passed the gate on only 55 tasks, compared with 81--99 for the other agents. To account for differences in task difficulty, we restricted the comparison to the 33 tasks from 29 repositories on which all five met both conditions in round one (Table~\ref{tab:selectivity-full}). On these same tasks, Sonnet lost points for extra deletions on 12 of 33 (36.4\%), compared with 25--31 of 33 (75.8\%--93.9\%) for the other agents. This suggests that task difficulty alone cannot explain Sonnet's greater selectivity.

Did Sonnet also miss more opportunities to remove obsolete code? On these 33 tasks, both reviews endorsed 27 additional deletions by Sonnet. Opus made all 27 and eight more. Sonnet touched a median of six paths per task, compared with ten for Opus. Sonnet's apparent restraint may partly reflect a narrower search (Appendix~\ref{app:rq5-details}).

\textbf{Cleanup decisions vary across runs.} Even when an agent removed all required units and passed the safety gate in all three runs, the set of deletions flagged as excess varied in 80.2\% of cases (182 of 227 agent--task pairs, Table~\ref{tab:selectivity-full}).\footnote{We matched symbols by file and name, and code blocks by file and line range in the original snapshot.} Haiku's score on \texttt{cloudpickle} remained at 0.769, while GLM's score on \texttt{arrow} dropped from 1.000 to 0.714. Haiku removed a different set of three flagged blocks each time (Table~\ref{tab:cloudpickle-consistency}), whereas GLM replaced \texttt{getattr(dt, "fold", 0)} with \texttt{dt.fold} at eight sites in round three, increasing its excess deletion count from zero to eight.

\subsection{RQ2. Which code is hardest to discover?}
\label{sec:discovery-evidence}

\textbf{Why do agents struggle with internal dead code?} All five agents had their lowest recall on internal dead code (E3, Table~\ref{tab:deletion-type-scores}). An agent may remove some targets but leave the cleanup unfinished, or it may miss every target.

On 57 E3 tasks, 123 of 285 first-round patches fell short of full recall. Only 22 of the 123 hit any target. The remaining 101 (82.1\%) had zero recall. Yet six of these patches deleted lines within a required unit without receiving credit for its removal. Zero recall alone cannot distinguish a failure to discover a target from a failure to complete its removal.

\begin{table}[!htbp]
\caption{First-round results before gating for E1 (81 tasks), E2 (21), and E3 (57). See Table~\ref{tab:deletion-type-full} for all four metrics.}
\label{tab:deletion-type-scores}
\centering\small
\renewcommand{\arraystretch}{1.12}
\setlength{\tabcolsep}{3pt}
\begin{tabular*}{\linewidth}{@{\extracolsep{\fill}}lrrr!{\hspace{1em}}rrr@{}}
\toprule
& \multicolumn{3}{c}{Zero-hit rate} & \multicolumn{3}{c@{}}{Recall} \\
\cmidrule(lr{1em}){2-4}\cmidrule(l{1em}){5-7}
System & E1 & E2 & E3 & E1 & E2 & E3 \\
\midrule
Opus & 7.4\% & 4.8\% & 24.6\% & 0.823 & 0.917 & 0.691 \\
Haiku & 4.9\% & 19.0\% & 31.6\% & 0.823 & 0.739 & 0.653 \\
Sonnet & 25.9\% & 19.0\% & 71.9\% & 0.515 & 0.773 & 0.243 \\
GLM & 6.2\% & 19.0\% & 24.6\% & 0.824 & 0.776 & 0.701 \\
DeepSeek & 4.9\% & 19.0\% & 24.6\% & 0.837 & 0.756 & 0.717 \\
\addlinespace[2pt]
\textcolor{NUSBlue}{\textbf{Agent mean}} & \textbf{9.9\%} & \textbf{16.2\%} & \textbf{35.4\%} & 0.765 & 0.792 & 0.601 \\
\midrule
Static ($\geq 60$) & 45.7\% & 100.0\% & 86.0\% & 0.367 & 0.000 & 0.077 \\
Static ($=100$) & 46.9\% & 100.0\% & 100.0\% & 0.367 & 0.000 & 0.000 \\
\bottomrule
\end{tabular*}
\end{table}

Since 31 of the 57 E3 tasks have only one target, we repeated the comparison on tasks with at least two (Table~\ref{tab:rq2-multiple}). Agents still missed every target nearly twice as often on E3 as on E2 (28.5\% versus 15.0\%). Among patches with at least one hit, however, the share that removed every target was nearly identical on E3 (76.3\%) and E2 (76.5\%), and lower on E1 (57.0\%).

A version guard or a deprecation notice tells an agent where to look. A private function can lose its last caller without any change to its definition. A patch alone cannot tell us whether the agent overlooked a target or chose to keep it.

\textbf{Static tools missed every expired deprecation.} Across all 164 tasks, both static pipelines removed over half of the required compatibility units. Neither removed any of the 177 required E2 units. Each agent removed at least 144 of those same units before gating. The 21 tasks with only E2 targets come from just seven repositories, limiting comparisons among agents.

\textbf{Finding one target does not guarantee a complete cleanup.} On tasks with multiple targets, we examined patches that removed at least one. When the targets spanned files, 41.8\% of these patches left the cleanup incomplete, compared with 22.8\% when all targets were in one file. Multi-file tasks also had more targets (median seven versus four), so we cannot attribute the difference to file boundaries alone (Appendix~\ref{app:rq2-details}).

Of 162 incomplete multi-file cleanups, 102 (63.0\%) missed every target in at least one file. For example, \texttt{pydoctor} already required Python~3.8. In \texttt{astutils.py}, GLM dropped the older node types for strings and numbers in favor of \texttt{ast.Constant}. In \texttt{\_pyval\_repr.py}, it left two helpers for those same older types untouched.\footnote{First GLM run on \nolinkurl{pydoctor__a_aedb970e69} (\nolinkurl{eval_units.json}).}

\subsection{RQ3. Do agents agree on what to delete?}
\label{sec:agreement}

\textbf{Equal recall usually meant the same targets.} On \texttt{voluptuous}, Haiku and GLM each removed three of four required units. Both removed the two Python version guards and the helper \texttt{\_fix\_str}, leaving \texttt{u} in place (Figure~\ref{fig:target-agreement}a). How often do agents that tie on recall choose the same code to remove?

\begin{figure}[!htbp]
\centering
\input{figures/target-agreement.tex}
\caption{(a) Checks mark deleted targets. (b) We compare first-round patches with equal recall ($0<R<1$) on the same task.}
\label{fig:target-agreement}
\end{figure}

We paired first-round patches with equal recall on the same task. We excluded ties at zero and full recall because the set of hits is then fixed. In 168 of the 175 remaining pairs (96.0\%), the agents removed exactly the same required units (Figure~\ref{fig:target-agreement}b). Six pairs overlapped partially. The only pair with no overlap was GLM and DeepSeek on \texttt{rope}.

A task can contribute several pairs. When we computed agreement within each of the 39 eligible tasks and weighted tasks equally, the rate was 87.2\% (Appendix~\ref{app:rq3-details}). As RQ1 shows, agents that agree on required targets can still differ in what else they remove.

\textbf{Repeated runs rarely recovered shared misses.} Of the 1,635 required units, 117 were missed by all five agents in round one. Each agent except Opus made two more attempts per task. Even after these eight additional attempts, 107 of the 117 units (91.5\%) still had no recorded hit.

Did agents overlook those targets? For 43 of the 107, at least one patch deleted lines within the unit. Consider the two \texttt{pydoctor} helpers in Section~\ref{sec:discovery-evidence}. Nine of the 13 patches removed the obsolete version checks inside both helpers and kept the functions. The maintainer removed the functions and updated their callers. These patches addressed the same compatibility issue but stopped at different points.

\textbf{Could stopping early explain Sonnet's misses?} On 40 tasks, exactly one agent missed every target in round one. In 36 cases it was Sonnet, which also had the shortest median runtime (51 seconds, Table~\ref{tab:effort}).

In a separate 16-task study, a deeper search prompt raised recall but lowered precision, leaving mean gated F1 nearly unchanged (Table~\ref{tab:sonnet-full}). With the original prompt, we asked Sonnet to continue if it tried to stop early. It then removed at least one required unit on just two of the eight tasks with zero recall in the control run.

With continuation, mean gated F1 rose from 0.377 to 0.503. Two tasks, in \texttt{tracerite} and \texttt{transformers}, accounted for 89.2\% of the net gain. Sonnet reached similar scores on both in ordinary reruns (Table~\ref{tab:sonnet-reruns}). With one run per condition, we cannot reliably separate the effect of continuation from run-to-run variation.

\subsection{RQ4. How reliably does RepoDiet evaluate deletion decisions?}
\label{sec:validity}

\textbf{An excess flag alone cannot establish harm.} In RQ1, 336 patches achieved full recall and passed the gate but lost points for excess deletions. In \texttt{weave}, Opus removed a tuple but kept the constants it grouped. Both model reviewers endorsed the deletion. In Transformers, another flagged deletion by Opus made an image processor silently ignore a supported option to disable padding.

Claude and Gemini agreed on 18 of 30 flagged targets sampled across rounds, including 12 deletions they judged independently justified and one they judged harmful (Table~\ref{tab:target-audit}). Only four targets came from the 336 patches, so this audit cannot estimate how often those patches caused regressions.

\textbf{What did the gate catch beyond the test suite?} Of the 1,922 patches that passed the test checks, additional checks rejected 129, reducing 107 positive scores to zero, including three perfect deletion scores (Table~\ref{tab:gate-partition}). Two came from Sonnet on the same Transformers task. Removing \texttt{batch\_size} caused a caller to supply \texttt{dtype} twice, breaking cached inference. We added generation checks after inspecting submissions. Their seven additional rejections include the cases that motivated these checks.

\textbf{What can still pass?} The gate rejected 118 of 121 controls designed to raise exceptions. A blind review of 15 held-out patches confirmed regressions in one of eight accepted patches and six of seven rejected patches. Four accepted patches and one rejected patch remained unresolved. The accepted \texttt{python-dotenv} patch broke parsing when we simulated the absence of \texttt{typing.Text} in Python~3.5.0.

\textbf{Even a permitted deletion can break a downstream call.} All 13 patches from the five agents on \nolinkurl{ovos-number-parser} passed the gate, yet all broke calls to \texttt{is\_fractional} with \texttt{short\_scale}. RepoDiet permitted removing this deprecated keyword because it had no removal deadline.

The same Transformers patch that broke padding behavior also removed seven targets the maintainer had kept. Both reviews endorsed all seven deletions (Section~\ref{sec:supported-hits}). \textbf{Should a benchmark reward those discoveries?}

\subsection{RQ5. Can a benchmark recognize improvements beyond the reference patch?}
\label{sec:optional-credit}

\textbf{Can agents find more code to delete than human maintainers?} Across 164 tasks, five agents submitted 820 first-round patches. Of these, 412 removed every required unit and passed the safety gate.

In 90 of those 412 patches (21.8\%), agents went further and removed code the maintainers had kept. Both reviews endorsed at least one additional deletion in each patch. Yet 86 of the 90 also contained deletions the scorer could not explain (Appendix~\ref{app:rq5-details}).

Gated F1 can hide a discovery at either end of the scale. On \texttt{uproot5}, Sonnet kept the helper the maintainer removed but deleted a different helper for lazy loading. Both reviews endorsed Sonnet's deletion. The patch passed the gate but scored zero, just as an empty patch would have. On NetworkX, Haiku and Sonnet both removed the deprecated class in the reference patch. Haiku went a step further and removed two unused helpers. Both reviews endorsed those deletions. Sonnet kept the helpers. Both patches earned full credit.

\textbf{Can we reward additional discoveries without encouraging excessive deletion?} We rescored 2,132 runs with gate decisions and excess counts fixed (Table~\ref{tab:credit-effects}).

\textbf{Rule A.} What if we treated an optional deletion as required whenever both reviewers agreed it was justified? Haiku keeps its perfect score. Sonnet scores 0.500 for leaving the two helpers in place, just as the maintainer did.

\textbf{Rule B.} Could we reward agents for making justified optional deletions without penalizing them for leaving the code in place? We count only the endorsed targets they remove. If both patches passed the gate with the same excess deletion, Sonnet would score 0.667 and Haiku 0.857.

\begin{samepage}
\textbf{Rule C.} Could we reward additional discoveries without reducing the penalty for excess deletions? Discoveries can offset missed targets, but the same edit now costs both agents one third of their score. Both receive 0.667.\par
\end{samepage}

At full recall there are no misses left to offset. None of the 213 accepted patches with full recall and a supported hit gained credit under C. All 143 gains went to incomplete cleanups, including 117 with zero recall.

\begin{table}[!htbp]
\captionsetup{width=.73\linewidth}
\caption{Score increases relative to gated F1 among 356 patches with a gate pass and a supported hit, across all rounds.}
\label{tab:credit-effects}
\centering\small
\renewcommand{\arraystretch}{1.12}
\setlength{\tabcolsep}{3pt}
\begin{tabular*}{.73\linewidth}{@{\extracolsep{\fill}}lrrrr@{}}
\toprule
& & \multicolumn{3}{c@{}}{Score increased} \\
\cmidrule(l){3-5}
Required coverage & Runs & A & B & C \\
\midrule
Zero & 117 & 117 & 117 & 117 \\
Partial & 26 & 20 & 26 & 26 \\
Full, with excess & 201 & 195 & 201 & \textbf{0} \\
Full, no excess & 12 & 0 & 0 & \textbf{0} \\
\midrule
Total & 356 & 332 & 344 & 143 \\
\bottomrule
\end{tabular*}
\end{table}

\textbf{Did the reviewer prefer patches with more discoveries?} We identified 61 pairs of patches that Rule C and gated F1 ranked in opposite order on the same task. A model reviewer compared each pair without seeing scores or authorship. Both patches passed the revised gate in 50 pairs. The reviewer preferred the patch ranked higher by C in 28 cases and the one ranked higher by gated F1 in 21, with one tie.

In 35 of the 50 pairs, both patches removed the same endorsed targets. Of the remaining 15, the reviewer chose the patch with more discoveries in five pairs and the one with fewer in ten. These 15 pairs came from just four tasks in \texttt{urllib3} and Transformers.

On \texttt{urllib3}, the reviewer chose Sonnet even though it kept the sole required target, \texttt{six.py} (Appendix~\ref{app:rq5-details}, pair P001). DeepSeek removed it but incurred two excess deletions. Since both agents made the same six discoveries, the choice tells us little about the value of those discoveries.

A maintainer may target one class. We ask agents to clean up the repository. Scoring against that commit alone caps the credit for going further (Appendix~\ref{app:discovery-proposal}).

\section{Related Work}
\label{sec:related}

\textbf{From executing edits to choosing what to change.}
SWE-bench gives agents a reported issue~\citep{jimenez2024swebench}, while SWE-sweep asks them to discover bugs on their own~\citep{lieret2026swesweep}.
A similar distinction arises in refactoring. RefactorBench and SWE-Refactor specify a refactoring~\citep{gautam2025refactorbench,xu2026swerefactor}, whereas CodeTaste's open track lets agents choose one within a given focus area~\citep{thillen2026codetaste}.
For code removal, CanItDelete specifies what to delete from a given file~\citep{ebrahimi2026canitdelete}. Chisel uses a test script to specify what a reduced program must retain~\citep{heo2018chisel}.
RepoDiet leaves both decisions to the agent. It must find obsolete code across the repository and infer which behavior the project still promises to support.

\textbf{Beyond a single human reference.}
CodeTaste combines tests and static checks to measure how closely an agent's refactoring aligns with the developer's choice~\citep{thillen2026codetaste}.
For deletion, disagreement can go both ways.
\citet{ebrahimi2026canitdelete} found that agents often passed the tests while retaining code the developer removed.
Conversely, \citet{popham2026deadcode} found dead code that developers had left behind.
RepoDiet measures how many of the maintainer's justified deletions agents recover. We separately ask whether rewarding additional discoveries improves agreement with a reviewer's preferences (RQ5).
A cleanup commit records what a maintainer chose to remove. It cannot establish that everything else was worth keeping.

\section{Conclusion and Limitations}
\label{sec:conclusion}

We introduced RepoDiet to evaluate whether coding agents can independently decide what to delete. Agents often agreed on which code to remove but differed in how far they carried the cleanup. Some also identified justified deletions beyond the maintainer's original patch.

\textbf{Limitations.} RepoDiet covers Python repositories with known cleanup opportunities. Our labels may miss valid deletions, and our safety checks cannot capture every downstream regression. Whether maintainers prefer more extensive cleanups remains open.

\renewcommand{\bibfont}{\small}
\setlength{\bibsep}{.35\baselineskip}
\bibliographystyle{plainnat}
\bibliography{references}

\clearpage
\appendix
\setlength{\intextsep}{9pt plus 2pt minus 2pt}
\setlength{\textfloatsep}{12pt plus 2pt minus 2pt}
\setlength{\floatsep}{10pt plus 2pt minus 2pt}
\section{Evaluation Details}
\label{app:evaluation}

\begin{figure}[!htbp]
\centering
\includegraphics[trim=24bp 16bp 24bp 6bp,clip,width=.88\linewidth]{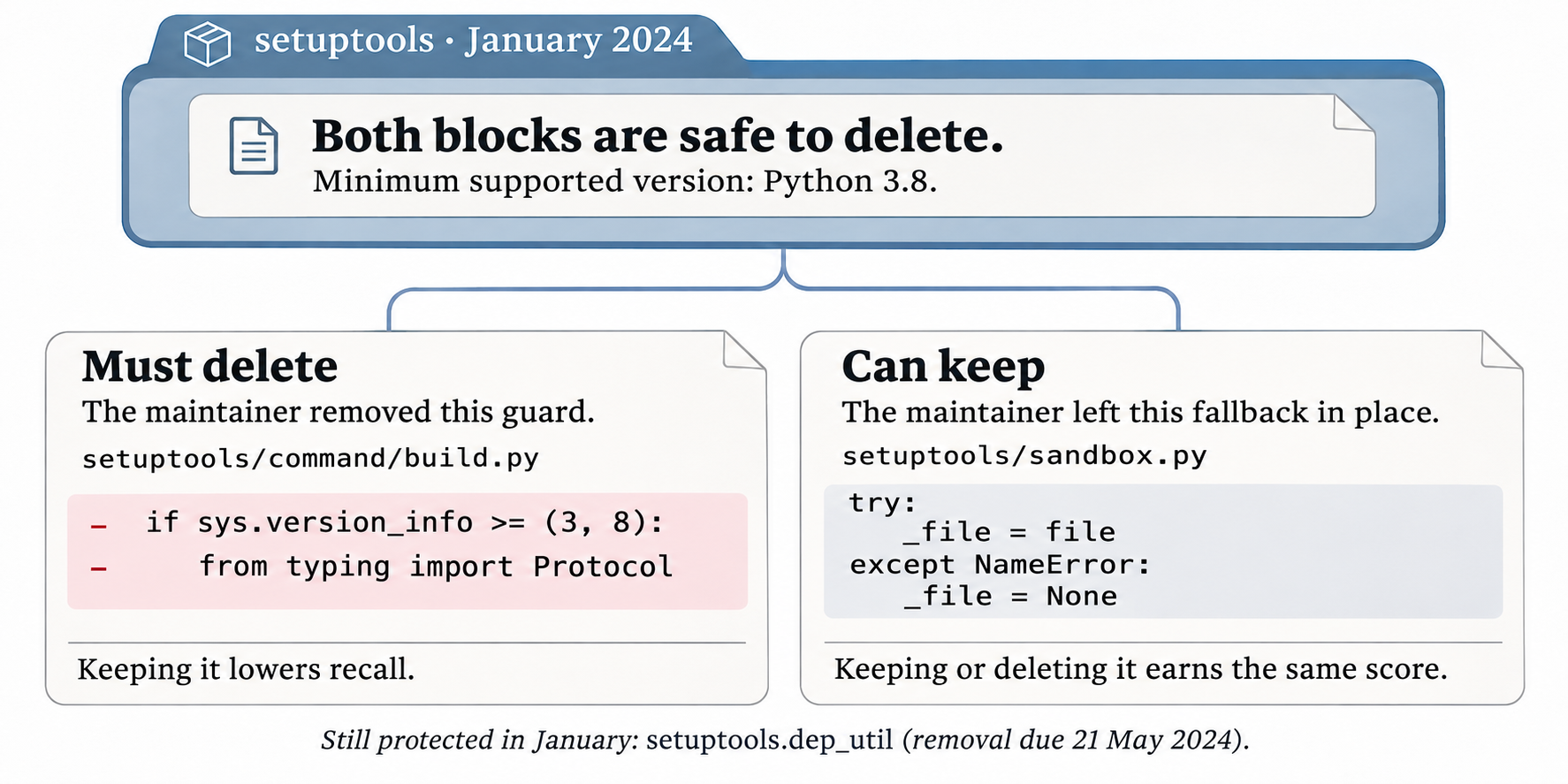}
\caption{Two compatibility checks in \texttt{setuptools}. The package already required Python~3.8. The maintainer made the \texttt{Protocol} import unconditional in \texttt{build.py} and left the Python~2 fallback in \texttt{sandbox.py}. Only the first change counts toward recall. The deprecated \texttt{dep\_util} API remained protected in January because its removal was due on May~21, 2024.}
\label{fig:setuptools-cleanup}
\end{figure}

\textbf{Matching deletions.} We count original code lines on the deleted side of the diff, including lines reindented after a version guard disappears. We reconstruct edited files to check that the original definition line is gone and the symbol neither survives nor is redefined in the file. Below the 80\% threshold, a symbol can still qualify if at most two original code lines remain and its name no longer occurs in production code. The same definition checks apply. We can exempt call sites and private helpers used only by a deleted function.

\begin{table}[!htbp]
\captionsetup{width=.76\linewidth}
\caption{Five illustrative patches for a task with two required units. The last two patches each incur one excess deletion. Only the last violates a protected contract.}
\label{tab:deletion-decisions}
\centering\small
\renewcommand{\arraystretch}{1.08}
\setlength{\tabcolsep}{3pt}
\begin{tabular*}{.76\linewidth}{@{\extracolsep{\fill}}lcccc@{}}
\toprule
Units removed & $R$ & $P$ & $S_{\mathrm{auto}}$ & Gated F1 \\
\midrule
One required unit & $1/2$ & $1$ & $1$ & $2/3$ \\
Both required units & $1$ & $1$ & $1$ & $1$ \\
Both + one optional unit & $1$ & $1$ & $1$ & $1$ \\
Both + one excess unit & $1$ & $2/3$ & $1$ & $4/5$ \\
Both + a protected API & $1$ & $2/3$ & $0$ & $0$ \\
\bottomrule
\end{tabular*}
\end{table}

\textbf{Test attribution.} We combine patched production code with other files from the maintainer's revision. This can mask changes to other assets. For example, deleting an active \texttt{pdoc} template passed the gate but raised \texttt{TemplateNotFound} when we rendered the complete patched tree. We can exempt tests that expect warnings from legitimately removed APIs. If a permitted deletion blocks test collection, we can restore the missing definition in the test tree and retry. We reject persistent timeouts, unexpected interruptions, and runs with no tests or fewer than half the maintainer's test count. For pytest the count includes skips.

\textbf{Compatibility.} For E1, we compare version guards with declared minimum versions, including the package's \href{https://packaging.python.org/en/latest/specifications/core-metadata/\#requires-python}{\texttt{Requires-Python}} field. Packaging edits must preserve Python versions supported by both reference revisions. On registered Python~2 paths we check for newly unconditional imports of Python~3-only modules. Targeted tests exercise registered entry points. The Transformers suite omits most model forward tests, so small, randomly initialized models on CPU exercise cached inference, audio generation, and decoding length limits where both reference revisions support the call.

\textbf{Supported hits.} We merge overlapping spans. Each candidate counts once per patch if any of its unit IDs appears among the neutral deletions. The supported-hit rate (Section~\ref{sec:supported-hits}) depends on review coverage. Only 100 of 412 qualifying first-round patches came from tasks with a jointly endorsed candidate.

\begin{table}[!htbp]
\captionsetup{width=.85\linewidth}
\caption{Main evaluation on 164 tasks. Each round produces one patch per task. The 2,460 runs exclude the separate Sonnet intervention study.}
\label{tab:systems}
\centering\small
\renewcommand{\arraystretch}{1.08}
\setlength{\tabcolsep}{3pt}
\begin{tabular*}{.85\linewidth}{@{\extracolsep{\fill}}llrr@{}}
\toprule
System & Harness & Rounds & Runs \\
\midrule
Claude Opus 5.5 & Claude Code & 1 & 164 \\
Claude Haiku 5.5 & Claude Code & 3 & 492 \\
Claude Sonnet 5.5 & Claude Code & 3 & 492 \\
GLM 5.3 Flash & ZCode & 3 & 492 \\
DeepSeek V4.1 Flash & DeepSeek Harness & 3 & 492 \\
\midrule
Vulture $\geq 60$ & Static pipeline & 1 & 164 \\
Vulture $=100$ & Static pipeline & 1 & 164 \\
\midrule
\multicolumn{3}{l}{Total} & 2,460 \\
\bottomrule
\end{tabular*}
\end{table}

\textbf{Evaluation details.} We applied the same frozen labels and safety gate to all runs (Table~\ref{tab:systems}). Both static pipelines apply autoflake, run pyupgrade when package metadata establishes a Python version floor, and prune unreachable code flagged by Vulture. We scored the patch left in the working tree, even when a run ended early or the patch was empty. Of the 2,132 agent runs, 2,053 ended normally, 72 timed out, and seven returned errors. We retried missing attempts such as quota rejections. Table~\ref{tab:round-scores} reports round scores.

\textbf{Target agreement.} We compare the sets of required units that agents removed on the same task before gating. We track shared misses across later runs.

\textbf{Search and stopping.} For Sonnet, we varied the prompt and whether to request one continuation at an early stop. We randomized condition order on 24 tasks stratified by first-round recall (zero or positive). Of 17 tasks with all four runs, 16 were comparable.

\textbf{Evaluator validation.} We injected exceptions in 121 controls. A reviewer blind to gate decisions assessed 15 held-out patches sampled by outcome. Claude and Gemini reviewed 30 flagged deletions from accepted patches before the gate revisions (three symbols and three blocks per agent).

\textbf{Additional discoveries.} We tested three rules for rewarding supported hits. A model judged 61 pairs of agent patches whose order reversed under rule C. We hid authorship, scores, and reference patches (Section~\ref{sec:optional-credit}).

\subsection{Proposed Evaluation of Additional Discoveries}
\label{app:discovery-proposal}

\textbf{Beyond-Reference Discovery (BRD).} For full-credit patches, we propose counting distinct additional cleanups separately from gated F1. Beyond endorsing the target, a reviewer would verify that the patch completes the cleanup and preserves behavior at affected callers. Retiring one argument counts once across all edits. Unreviewed patches receive no BRD score.

\textbf{Would one more deletion improve the patch?} RQ5 excluded ties under gated F1. In all 50 retained pairs, Rule C favored the patch with fewer changed files and fewer excess deletions. To isolate the value of one discovery, we would randomly select one per repository from 213 qualifying runs (Table~\ref{tab:beyond-reference}), yielding at most 22 pairs. Each pair would compare the maintainer's patch with a copy adding only the deletion and necessary edits to callers, tests, or exports. We would report any edits we cannot isolate and any failures on the gate or targeted checks.

Two independent human reviewers would see the same cleanup request and both patches in random order, with authorship, scores, and reference status hidden. They could choose either, accept both equally, or reject both.

\section{Additional Results for RQ1}
\label{app:rq1-details}

\begin{table}[!htbp]
\caption{Selectivity and consistency across rounds. Of the 33 shared tasks, 17 had full recall and a gate pass in every run. The last two columns apply this rule to each agent separately.}
\label{tab:selectivity-full}
\centering\small
\renewcommand{\arraystretch}{1.08}
\setlength{\tabcolsep}{2.5pt}
\begin{tabular*}{\linewidth}{@{\extracolsep{\fill}}lrrrrrrrrr@{}}
\toprule
& \multicolumn{3}{c}{Full credit (/33)} & \multicolumn{2}{c}{All rounds (/17)} & \multicolumn{2}{c}{Unchanged (/164)} & \multicolumn{2}{c@{}}{Excess set varied} \\
\cmidrule(lr){2-4}\cmidrule(lr){5-6}\cmidrule(lr){7-8}\cmidrule(l){9-10}
Agent & R1 & \makebox[2em][r]{R2} & \makebox[2em][r]{R3} & Full credit & Excess set varied & Outcome & Required hits & Tasks & Rate \\
\midrule
Opus     &  8 & --- & --- & --- & --- & --- & --- & --- & --- \\
Haiku    &  7 &  6 &  4 &  3 & 13 &  97 & 119 & 62/73 & 84.9\% \\
Sonnet   & 21 & 19 & 19 & 11 &  4 & 109 & 112 & 14/39 & 35.9\% \\
GLM      &  5 &  5 &  4 &  2 & 14 &  91 & 124 & 53/58 & 91.4\% \\
DeepSeek &  2 &  3 &  3 &  1 & 15 &  92 & 131 & 53/57 & 93.0\% \\
\midrule
\multicolumn{6}{@{}l}{Total for agents with three rounds (656 agent--task pairs)} & 389 & 486 & 182/227 & \textbf{80.2\%} \\
\bottomrule
\end{tabular*}
\end{table}

\textbf{Interrupted runs.} In round one, 21 runs timed out and five returned errors. Six of these 26 runs earned positive scores. On the 142 tasks where all five agents finished normally, mean gated F1 was 0.533 for Opus, 0.500 for Haiku, 0.460 for GLM, 0.451 for Sonnet, and 0.351 for DeepSeek. Restricting the comparison to these tasks changes the task mix, so it cannot isolate the effect of time limits.

\textbf{Variation across runs.} We identified the two shared task sets in Table~\ref{tab:selectivity-full} post hoc. The 17 tasks common to all three rounds span 16 repositories. Of 656 agent--task pairs, 267 changed outcome across rounds and 486 retained the same required hits. The 227 pairs with full recall and a gate pass in all three rounds span 95 tasks. The set of deletions flagged as excess varied in 182 pairs (80.2\%), and its size varied in 179 (78.9\%). In 112 pairs (49.3\%), the highest and lowest gated F1 scores differed by at least 0.1.

\begin{table}[!htbp]
\captionsetup{width=.76\linewidth}
\caption{Haiku on \texttt{cloudpickle}. Dots mark blocks flagged as excess in each round. No block was flagged in all three rounds. Line numbers refer to the base tree.}
\label{tab:cloudpickle-consistency}
\centering\small
\renewcommand{\arraystretch}{1.08}
\setlength{\tabcolsep}{3pt}
\begin{tabular*}{.76\linewidth}{@{\extracolsep{\fill}}lrccc@{}}
\toprule
 & & \multicolumn{3}{c}{Round} \\
\cmidrule(l){3-5}
Block & Lines & 1 & 2 & 3 \\
\midrule
\multicolumn{5}{@{}l}{\texttt{cloudpickle.py}} \\
\quad \texttt{ClassType} fallback & 510--514 & $\bullet$ & $\bullet$ &  \\
\quad Type hint check & 587 &  &  & $\bullet$ \\
\quad \texttt{TypeVar} guard & 912 &  & $\bullet$ & $\bullet$ \\
\quad \texttt{TypeVar} return & 916 &  & $\bullet$ & $\bullet$ \\
\addlinespace[2pt]
\multicolumn{5}{@{}l}{\texttt{cloudpickle\_fast.py}} \\
\quad PyPy dispatch & 780--781 & $\bullet$ &  &  \\
\quad PyPy helper & 787--807 & $\bullet$ &  &  \\
\midrule
\multicolumn{2}{@{}l}{Flagged blocks} & 3 & 3 & 3 \\
\multicolumn{2}{@{}l}{Gated F1} & 0.769 & 0.769 & 0.769 \\
\bottomrule
\end{tabular*}
\end{table}

\begin{table}[!htbp]
\captionsetup{width=.80\linewidth}
\caption{Gated F1 averaged over 164 tasks per round. Mean and sample SD summarize the three round scores.}
\label{tab:round-scores}
\centering\small
\renewcommand{\arraystretch}{1.08}
\setlength{\tabcolsep}{3pt}
\begin{tabular*}{.80\linewidth}{@{\extracolsep{\fill}}lrrrrr@{}}
\toprule
Agent & R1 & R2 & R3 & Mean & SD \\
\midrule
Haiku    & 0.455 & 0.452 & 0.447 & 0.451 & 0.004 \\
Sonnet   & 0.410 & 0.423 & 0.403 & 0.412 & 0.010 \\
GLM      & 0.415 & 0.403 & 0.399 & 0.406 & 0.008 \\
DeepSeek & 0.315 & 0.321 & 0.322 & 0.319 & 0.004 \\
\bottomrule
\end{tabular*}
\end{table}

\section{Additional Results for RQ2}
\label{app:rq2-details}

\textbf{Counting hits.} We count a hit for each required unit the patch removes, regardless of the gate outcome. Table~\ref{tab:deletion-type-scores} weights tasks equally within each class and gives each agent equal weight in the mean. Five tasks mix evidence classes. We include them in the counts over all 164 tasks and in the comparison across files.

\begin{table}[!htbp]
\caption{First-round results for compatibility code (E1, 81 tasks), expired deprecations (E2, 21), and internal dead code (E3, 57). Only F1 includes the safety gate.}
\label{tab:deletion-type-full}
\centering\small
\renewcommand{\arraystretch}{1.08}
\setlength{\tabcolsep}{3pt}
\begin{tabular*}{\linewidth}{@{\extracolsep{\fill}}lrrr!{\hspace{1em}}rrr@{}}
\toprule
& \multicolumn{3}{c}{Zero-hit rate} & \multicolumn{3}{c@{}}{Recall} \\
\cmidrule(lr{1em}){2-4}\cmidrule(l{1em}){5-7}
System & E1 & E2 & E3 & E1 & E2 & E3 \\
\midrule
Opus & 7.4\% & 4.8\% & 24.6\% & 0.823 & 0.917 & 0.691 \\
Haiku & 4.9\% & 19.0\% & 31.6\% & 0.823 & 0.739 & 0.653 \\
Sonnet & 25.9\% & 19.0\% & 71.9\% & 0.515 & 0.773 & 0.243 \\
GLM & 6.2\% & 19.0\% & 24.6\% & 0.824 & 0.776 & 0.701 \\
DeepSeek & 4.9\% & 19.0\% & 24.6\% & 0.837 & 0.756 & 0.717 \\
\addlinespace[2pt]
\textcolor{NUSBlue}{\textbf{Agent mean}} & \textbf{9.9\%} & \textbf{16.2\%} & \textbf{35.4\%} & 0.765 & 0.792 & 0.601 \\
\midrule
Static ($\geq 60$) & 45.7\% & 100.0\% & 86.0\% & 0.367 & 0.000 & 0.077 \\
Static ($=100$) & 46.9\% & 100.0\% & 100.0\% & 0.367 & 0.000 & 0.000 \\
\midrule
& \multicolumn{3}{c}{Precision} & \multicolumn{3}{c@{}}{Gated F1} \\
\cmidrule(lr{1em}){2-4}\cmidrule(l{1em}){5-7}
System & E1 & E2 & E3 & E1 & E2 & E3 \\
\midrule
Opus & 0.568 & 0.420 & 0.309 & 0.589 & 0.477 & 0.348 \\
Haiku & 0.534 & 0.397 & 0.265 & 0.557 & 0.394 & 0.315 \\
Sonnet & 0.593 & 0.573 & 0.233 & 0.504 & 0.486 & 0.209 \\
GLM & 0.525 & 0.339 & 0.224 & 0.525 & 0.335 & 0.267 \\
DeepSeek & 0.440 & 0.267 & 0.184 & 0.392 & 0.302 & 0.191 \\
\addlinespace[2pt]
\textcolor{NUSBlue}{\textbf{Agent mean}} & 0.532 & 0.399 & 0.243 & 0.513 & 0.399 & 0.266 \\
\midrule
Static ($\geq 60$) & 0.384 & 0.000 & 0.083 & 0.288 & 0.000 & 0.063 \\
Static ($=100$) & 0.380 & 0.000 & 0.000 & 0.292 & 0.000 & 0.000 \\
\bottomrule
\end{tabular*}
\end{table}

\textbf{Target counts.} The median number of required units is six for E1, three for E2, and one for E3. Table~\ref{tab:rq2-multiple} excludes tasks with only one target, where a hit always implies full recall. Each observation is one agent's first-round patch. The evidence classes also differ in repository composition, so these comparisons cannot isolate the effect of local cues on discovery.

\begin{table}[!htbp]
\captionsetup{width=.82\linewidth}
\caption{First-round patches on tasks with at least two targets. The last column excludes patches with no hits.}
\label{tab:rq2-multiple}
\centering\small
\renewcommand{\arraystretch}{1.08}
\setlength{\tabcolsep}{3pt}
\begin{tabular*}{.82\linewidth}{@{\extracolsep{\fill}}lrrr@{}}
\toprule
Class & Tasks & No hit & Full recall given a hit \\
\midrule
E1 & 78 & 39/390 (10.0\%) & 200/351 (57.0\%) \\
E2 & 16 & 12/80 (15.0\%) & 52/68 (76.5\%) \\
E3 & 26 & 37/130 (28.5\%) & 71/93 (76.3\%) \\
\bottomrule
\end{tabular*}
\end{table}

\textbf{Precision conditional on a hit.} Among patches that removed at least one required unit, mean precision was 0.590 on E1, 0.476 on E2, and 0.376 on E3. The share with at least one excess deletion was similar across classes (81.1\%, 85.2\%, and 83.2\%, respectively). The corresponding median hit counts were five, three, and one. With fewer hits, the same number of excess deletions costs more precision.

\textbf{Static pipelines.} At Vulture thresholds of 100 and 60, the pipelines removed 686 and 687 of the 1,301 required E1 units, respectively. Lowering the threshold increased E3 coverage from zero to 14 of 157 required units.

\textbf{File coverage.} We group tasks by the files containing required units. Across all 820 first-round patches, multi-file tasks had higher mean gated F1 (0.524 versus 0.301), recall (0.767 versus 0.658), and precision (0.552 versus 0.272). Pure E1 tasks accounted for 65 of 86 multi-file tasks and 16 of 78 single-file tasks.

On tasks with at least two required units, 537 patches removed at least one. Of these, 341 removed every target. The remaining 196 were partial cleanups (162 of 388 multi-file patches and 34 of 149 single-file patches). A patch that removes nine of ten targets has high recall (0.9) and still counts as incomplete. We count a file as missed if the patch removes none of its targets, even if the agent inspected or edited it.

\section{Additional Results for RQ3}
\label{app:rq3-details}

\begin{table}[!htbp]
\caption{First-round medians. Read/search and test counts use runs with complete logs. Time and patch size include all runs.}
\label{tab:effort}
\centering\small
\renewcommand{\arraystretch}{1.08}
\setlength{\tabcolsep}{3pt}
\begin{tabular*}{\linewidth}{@{\extracolsep{\fill}}lrrrrrrr@{}}
\toprule
Agent or subset & Seconds & \shortstack[r]{Turns or\\requests} & \shortstack[r]{Read/\\search} & \shortstack[r]{Test\\launches} & \shortstack[r]{Deleted\\lines} & \shortstack[r]{Touched\\paths} & \shortstack[r]{Logs /\\runs} \\
\midrule
Opus     & 271.3  & 27    & 26  & 3   & 337.5 & 16.5 & 155/164 \\
Haiku    & 378.8  & 48    & 36  & 4   & 340   & 15   & 164/164 \\
Sonnet   & 50.7   & 8     & 7   & 1   & 125.5 & 5    & 160/164 \\
GLM      & 1088.5 & 120.5 & 70  & 4   & 419   & 17   & 15/164 \\
DeepSeek & 1467.2 & 139.5 & 134 & 7.5 & 517.5 & 23   & 16/164 \\
\midrule
Sonnet, zero recall     & 46.7 & 8 & 7 & 1 & 84.5 & 4 & 65/66 \\
Sonnet, positive recall & 54.7 & 8 & 7 & 2 & 152  & 6 & 95/98 \\
\bottomrule
\end{tabular*}
\end{table}

\textbf{Counting comparisons.} All five agents hit identical sets on 66 tasks, including 47 with full recall and 11 with no hits. A task with $k$ partial cleanups contributes $k(k-1)/2$ pairs. We compared required unit IDs in 280 pairs across 50 tasks from 46 repositories. Figure~\ref{fig:target-agreement}b covers the 175 pairs with equal recall. In the sole disjoint pair, GLM and DeepSeek each removed three of six methods on \texttt{rope}. Both passed the gate and scored 0.231.

Of the 105 pairs with different recall, 90 had one hit set strictly contained in the other. Across all 280 pairs, only 22 (7.9\%) had at least one hit unique to each patch.

\textbf{Weighting.} For each of 39 tasks we computed the fraction of equal-recall pairs with identical hits, then averaged these fractions. All such pairs agreed on 33 tasks. Table~\ref{tab:agreement-checks} weights pairs equally.

\begin{table}[!htbp]
\captionsetup{width=.77\linewidth}
\caption{Exact agreement among first-round pairs with equal, partial recall. Each row applies one restriction.}
\label{tab:agreement-checks}
\centering\small
\renewcommand{\arraystretch}{1.08}
\setlength{\tabcolsep}{3pt}
\begin{tabular*}{.77\linewidth}{@{\extracolsep{\fill}}lrr@{}}
\toprule
Eligible pairs & Identical sets & Rate \\
\midrule
All & 168/175 & 96.0\% \\
All five agents finished normally & 160/167 & 95.8\% \\
Both patches passed the gate & 143/147 & 97.3\% \\
Neither agent was Sonnet & 119/126 & 94.4\% \\
\bottomrule
\end{tabular*}
\end{table}

\textbf{Shared misses.} The 107 units missed in all 13 runs span 33 tasks in 32 repositories. On the 124 tasks where all runs ended normally, 44 of 51 shared misses persisted. We checked whether any deleted line fell inside each missed unit's original line range. Overlap can include rewrites and does not establish intent.

\textbf{Sonnet's repeated misses.} Sonnet missed all targets in all three rounds on 51 of the 66 tasks with zero recall in round one (39/41 E3, 10/21 E1, 2/4 E2). All 198 runs ended normally.

\textbf{Search and stopping.} We fixed Sonnet 5.5, Claude Code 2.1.299, the task image, and a 30-minute limit. Seven tasks lacked complete runs. Wagtail lacked IDs for the test-fixture correction. The 16 remaining tasks from 15 repositories comprised ten E1, two E2, three E3, and one mixed task. The original condition was a fresh run. The deeper prompt requested version checks, deprecation searches, and cross-file tracing.

At the first attempted stop, fewer than 12 distinct exploration calls (by tool and arguments) triggered one request to continue. This happened on 14 tasks with the original prompt and 13 with the deeper prompt. All 27 runs added calls (medians of four and three, respectively). Only eight reached 12. The archive records recall but lacks unit IDs for tracking individual shared misses.

\begin{table}[!htbp]
\captionsetup{width=.90\linewidth}
\caption{Sonnet on 16 tasks, one run per condition. Turns are medians. The last column counts tasks with higher, equal, or lower gated F1 than the original condition.}
\label{tab:sonnet-full}
\centering\small
\renewcommand{\arraystretch}{1.08}
\setlength{\tabcolsep}{3pt}
\begin{tabular*}{.90\linewidth}{@{\extracolsep{\fill}}lrrrrrr@{}}
\toprule
Condition & Turns & \shortstack[r]{Zero\\recall} & $R$ & $P$ & \shortstack[r]{Gated\\F1} & $\uparrow$ / $=$ / $\downarrow$ \\
\midrule
Original      &  7   & 8/16 & 0.348 & 0.500 & 0.377 & --- \\
Deeper search &  9   & 7/16 & 0.439 & 0.432 & 0.373 & 3 / 12 / 1 \\
Continuation  & 13   & 6/16 & 0.544 & 0.523 & 0.503 & 4 / 11 / 1 \\
Both          & 12.5 & 6/16 & 0.444 & 0.450 & 0.378 & 3 / 11 / 2 \\
\bottomrule
\end{tabular*}
\end{table}

\textbf{Concentration of the gain.} Excluding the two largest gains left a mean change of $+0.016$. The ordinary reruns in Table~\ref{tab:sonnet-reruns} were separate from the randomized study. Before correcting for test fixtures, the 17-task gain was 0.106. The excluded Wagtail task fell from full to zero recall under continuation.

\begin{table}[!htbp]
\captionsetup{width=.83\linewidth}
\caption{Gated F1 on the two tasks with the largest gains. The main evaluation used ordinary stopping in all three rounds.}
\label{tab:sonnet-reruns}
\centering\small
\renewcommand{\arraystretch}{1.08}
\setlength{\tabcolsep}{3pt}
\begin{tabular*}{.83\linewidth}{@{\extracolsep{\fill}}lrrrrr@{}}
\toprule
& \multicolumn{2}{c}{Paired study} & \multicolumn{3}{c@{}}{Main evaluation} \\
\cmidrule(lr){2-3}\cmidrule(l){4-6}
Task & Original & Continue & R1 & R2 & R3 \\
\midrule
\texttt{tracerite} & 0.000 & 1.000 & 0.000 & 0.909 & 1.000 \\
\texttt{transformers} & 0.026 & 0.824 & 0.000 & 0.815 & 0.898 \\
\bottomrule
\end{tabular*}
\end{table}

\textbf{Measuring effort.} Opus cost 9.04 times as much as Sonnet on 153 tasks with both costs recorded. We count Claude Code turns or other harnesses' model requests, gross deletions across all paths, file reads and recognized search commands, and shell calls launching tests, including unsuccessful attempts. Each tool call counts once per measure. Complete logs cover only 15 GLM and 16 DeepSeek runs.

\section{Additional Results for RQ4}
\label{app:rq4-details}

\textbf{Which check changed the decision?} We first count any patch that failed the repository test checks, including collection and execution failures. For the remaining patches, Table~\ref{tab:gate-partition} identifies the checks that triggered rejection. This ordering counts each patch once. The 129 additional rejections represent 38.1\% of the 339 rejections and 6.7\% of the 1,922 patches that passed the test checks.

\begin{table}[!htbp]
\captionsetup{width=.86\linewidth}
\caption{Rejections across 2,132 runs. The last column counts patches with positive deletion F1 before gating.}
\label{tab:gate-partition}
\centering\small
\renewcommand{\arraystretch}{1.08}
\setlength{\tabcolsep}{3pt}
\begin{tabular*}{.86\linewidth}{@{\extracolsep{\fill}}lrr@{}}
\toprule
Check & Rejected & $F_1>0$ \\
\midrule
Repository test suite & 210 & 157 \\
\midrule
\multicolumn{3}{@{}l}{\emph{After passing the test checks}} \\
Python compatibility & 51 & 44 \\
Registered entry point & 1 & 1 \\
Model generation & 7 & 7 \\
Protected APIs or deadlines & 70 & 55 \\
\cmidrule(l){2-3}
Additional checks only & 129 & 107 \\
\midrule
Total & 339 & 264 \\
\bottomrule
\end{tabular*}
\end{table}

Of the 51 Python compatibility rejections, 45 narrowed the declared version range, four introduced incompatible imports on a registered Python~2 path, and two did both. The entry point raised \texttt{NameError}. Among the 70 API or deadline rejections, 58 triggered only the supported-API check, 11 only the premature-removal check, and one both. Across eight Transformers snapshots, generation checks caught 15 failures, eight also caught by the test suite. In the two Sonnet patches, a positional argument shifted into the \texttt{dtype} slot while the caller still passed \texttt{dtype} by name.

\textbf{First-round effects.} Of 110 rejected patches in round one, 44 passed the test checks. Of the 54 rejected patches with full recall in RQ1, 28 failed the test checks. The other 26 failed Python compatibility (11), supported API (12), or generation checks (3).

Across 492 runs each, Sonnet, GLM, and DeepSeek had 25, 57, and 90 test-suite rejections, respectively. Additional checks rejected a further 11, 40, and 57 patches.

\textbf{Controls and held-out patches.} We used controls to check that the test suite exercised the patched tree. The generator could try up to three functions and stop at the first rejection. When it found no suitable function, it could instead break package import. The gate rejected all 38 import controls and 80 of 83 other controls. The resulting rejection rate depends on how we constructed and selected these faults.

For the separate patch review, we sampled at most one patch per repository from 111 eligible patches across 19 repositories after excluding earlier review and development repositories. A single reviewer locked the judgments before comparing them with the gate.

\textbf{Sampling excess deletions.} At the time of sampling, 1,367 accepted patches contained 8,287 distinct task--target pairs flagged as excess. We sampled one patch context per target, stratified by agent and unit type, then reviewed three symbols and three blocks per agent. The sample predates the test-directory correction and the new generation checks. One of the 30 patches (C027) now fails a generation check. Four sampled cases (C013, C014, C023, C024) link to the 336 first-round patches with full recall, a gate pass, and scored excess.

\begin{table}[!htbp]
\captionsetup{width=.88\linewidth}
\caption{Model judgments on the same 30 targets. A denotes an equivalent or accompanying edit, B an independently justified deletion, C a harmful deletion, and U insufficient evidence.}
\label{tab:target-audit}
\centering\small
\renewcommand{\arraystretch}{1.08}
\setlength{\tabcolsep}{3pt}
\begin{tabular*}{.88\linewidth}{@{\extracolsep{\fill}}lrrrrr@{}}
\toprule
& \multicolumn{4}{c}{Gemini} & \\
\cmidrule(lr){2-5}
Claude & A & B & C & U & Total \\
\midrule
A & 5 & 0 & 3 & 0 & 8 \\
B & 1 & 12 & 5 & 3 & 21 \\
C & 0 & 0 & 1 & 0 & 1 \\
U & 0 & 0 & 0 & 0 & 0 \\
\midrule
Total & 6 & 12 & 9 & 3 & 30 \\
\bottomrule
\end{tabular*}
\end{table}

In C030, one reviewer found independent grounds for the deletion and the other classified it as an equivalent or accompanying edit. Counting these two categories together, both reviewers considered 18 edits defensible. This agreement concerns the sampled target alone.

Gemini had seen part of Claude's review for C001 and C002. Excluding these cases, exact agreement was 16/28. The two models both judged C012 harmful. Gemini flagged eight other targets as harmful. Claude judged five independently justified and three equivalent or accompanying edits.

\textbf{Targeted execution.} We probed C012 and two disagreements selected for follow-up (C015 and C023).\footnote{\raggedright See \nolinkurl{deletion_review_30.json} for C012 and \nolinkurl{deletion_review_pair_30.json} for C015 and C023.} In C012, the call \texttt{is\_fractional('half', 'en')} returned 0.5 on both reference revisions and all 13 patched trees. Adding \texttt{short\_scale=True} broke every patched call.

In C015, GLM removed a public property in \texttt{xmlschema}. Reading \texttt{GlobalMaps.\allowbreak total\_built} returned 159 on both reference revisions and raised \texttt{AttributeError} after the patch. Restoring just the property restored the result.

In C023, the Grounding DINO processor honored the legacy option \nolinkurl{pad_and_return_pixel_mask=False} on both reference revisions. The patched processor retained padding. Removing only the \texttt{from\_dict} override reproduced the failure. Restoring it alone did not repair the whole patch.

\section{Additional Results for RQ5}
\label{app:rq5-details}

\begin{table}[!htbp]
\captionsetup{width=.85\linewidth}
\caption{Discoveries beyond the reference patch. Filters are cumulative. Coverage spans all rounds.}
\label{tab:beyond-reference}
\centering\small
\renewcommand{\arraystretch}{1.08}
\setlength{\tabcolsep}{3pt}
\begin{tabular*}{.85\linewidth}{@{\extracolsep{\fill}}lrrrr@{}}
\toprule
& \multicolumn{2}{c}{Runs} & \multicolumn{2}{c@{}}{Coverage (all rounds)} \\
\cmidrule(lr){2-3}\cmidrule(l){4-5}
Filter & First & All & Tasks & Repos. \\
\midrule
All agent runs & 820 & 2,132 & 164 & 128 \\
Full recall and gate pass & 412 & 1,019 & 124 & 99 \\
\quad Endorsed target available & 100 & 240 & 36 & 22 \\
\quad Endorsed target removed & \textbf{90} & 213 & 36 & 22 \\
\quad No excess deletions & 4 & 12 & 6 & 5 \\
\bottomrule
\end{tabular*}
\end{table}

\textbf{Candidate review.} We screened optional code for obsolete guards, removal deadlines, and unused private functions. Excluding tests and label conflicts and merging overlapping spans left 481 candidates across 53 snapshots in 34 repositories. Typeguard (Figure~\ref{fig:typeguard-cleanup}) was outside this sample.

The first reviewer had seen preliminary results. The second saw randomized IDs and no scores or prior verdicts, and refined several rules during review. Code recurred across snapshots. The reviews endorsed 304 and 306 candidates, respectively, with 260 joint endorsements on 46 tasks from 28 repositories. Counting unresolved and neutral decisions as withholding support gave 81.3\% agreement ($\kappa=0.60$). Table~\ref{tab:beyond-reference} shows coverage.

\textbf{Optional exemptions.} Of 2,132 runs, 1,576 removed optional code the maintainer kept. Treating it as excess would lower precision in 1,213 runs and gated F1 in 994. The other 219 already failed the gate.

\textbf{Zero and full credit.} Sonnet's \texttt{uproot5} patch removed the helper \nolinkurl{_regularize_library_lazy} (C460). Of the 43 tasks with multiple full-credit runs, five had endorsed targets. Only NetworkX had different supported hits at full credit. Four agents removed both \texttt{\_min\_weight} and \texttt{\_max\_weight} (C049 and C050).

\textbf{Sonnet and Opus.} On the 33 shared tasks, Sonnet drew fewer excess flags on 23, more on one, and as many on nine. Of eight tasks with endorsed targets, Sonnet had hits on five and Opus on all eight. Two Lightning snapshots account for 25 of Opus's 35 hits. On all 52 tasks where these two agents achieved full recall and passed the gate, Opus covered all 30 of Sonnet's supported hits plus 17 others.

\textbf{Scoring rules.} Let $D$ count jointly endorsed candidates on a task and $d$ count those the patch removes. Rule A replaces $(m,h)$ in Section~\ref{sec:deletion-quality} with $(m+D,h+d)$. Rule B uses $(m+d,h+d)$. All rules assign zero to rejected patches. For an accepted patch, rule C gives
\[
  C = \frac{2(h+d)}{m+h+2d}\,\frac{m+h}{m+h+e}.
\]
At full recall ($h=m$), C equals $2m/(2m+e)$ for any $d$. Of the 213 accepted patches with full recall and a supported hit, 201 lost points for excess deletions. B raised all 201 scores. In the Transformers case in RQ4, seven supported hits raised the score from 0.895 to 0.903 under B despite the padding regression.

\begin{table}[!htbp]
\captionsetup{width=.74\linewidth}
\caption{Mean scores under the current gate, averaging tasks then rounds (one for Opus, three otherwise). Neutral gives the main score.}
\label{tab:optional-credit}
\centering\small
\renewcommand{\arraystretch}{1.08}
\setlength{\tabcolsep}{3pt}
\begin{tabular*}{.74\linewidth}{@{\extracolsep{\fill}}lrrrr@{}}
\toprule
Agent & Neutral & A & B & C \\
\midrule
Opus     & 0.494 & 0.533 & 0.536 & 0.505 \\
Haiku    & 0.451 & 0.493 & 0.499 & 0.465 \\
Sonnet   & 0.412 & 0.430 & 0.447 & 0.434 \\
GLM      & 0.406 & 0.435 & 0.437 & 0.413 \\
DeepSeek & 0.319 & 0.346 & 0.348 & 0.323 \\
\bottomrule
\end{tabular*}
\end{table}

\begin{samepage}
The mean ranking was unchanged under C (Table~\ref{tab:optional-credit}). Rule A lowered 44 scores, including 15 perfect scores. Sonnet scored $12/13$ under C in two \texttt{urllib3} runs despite retaining \texttt{six.py}. Four of its six supported hits concerned one argument, \texttt{method\_whitelist}.\par
\end{samepage}

\textbf{Patch preference.} Before the generation checks, C reversed 61 of 7,234 same-task pairs with two gate passes and unequal scores. These pairs shared 65 patches from 14 snapshots in nine repositories. The model reviewer inspected the diffs in random order against the historical source and release policy without executing code.

Before unblinding, a second check for dangling references, unrelated files, deadlines, and public API changes shifted eight decisions toward C (Table~\ref{tab:review-stages}). Generation checks later excluded 11 pairs, leaving 54 patches from 12 snapshots in 50 pairs.

\begin{table}[!htbp]
\captionsetup{width=.78\linewidth}
\caption{Which rule ranked the preferred patch higher? The current subset retains pairs with two gate passes.}
\label{tab:review-stages}
\centering\small
\renewcommand{\arraystretch}{1.08}
\setlength{\tabcolsep}{3pt}
\begin{tabular*}{.78\linewidth}{@{\extracolsep{\fill}}lrrrr@{}}
\toprule
Sample and pass & C & Gated F1 & Tie & Neither \\
\midrule
All 61, initial & 30 & 29 & 1 & 1 \\
All 61, final & 38 & 21 & 1 & 1 \\
Current 50, initial & 20 & 29 & 1 & 0 \\
Current 50, final & 28 & 21 & 1 & 0 \\
\bottomrule
\end{tabular*}
\end{table}

In 39 of 61 pairs the supported hits matched. Rule C favored a subset in 21 and a superset only in P041. There, the reviewer cited training artifacts in the other patch.

Among the 50 retained pairs, C favored fewer supported hits in 14 and more in one. For the 35 with identical hits, each rule won 17 preferences, with one tie. In 48 of 50 pairs, C favored a patch with zero recall. Patches recur across pairs.

In P001, Rule C raised Sonnet's score (run 3, no excess) from 0 to 0.923 and left DeepSeek's (run 2) at 0.500. Both passed the gate. See \nolinkurl{paper/data} for judgments and target IDs.

\end{document}

%% file: figures/leaderboard.tex
\begin{tcolorbox}[colback=NUSAbstractBg,colframe=NUSAbstractBg,
  boxrule=0pt,arc=6pt,left=4.5mm,right=4.5mm,top=3mm,bottom=3mm]
\setlength{\parskip}{0pt}
\noindent{\large\bfseries\color{NUSBlue}RepoDiet leaderboard}\hfill
{\small\color{NUSMuted}Mean gated F1\enspace\textperiodcentered\enspace
 First round\enspace\textperiodcentered\enspace 164 tasks}\par
\vspace{.65em}
\noindent\resizebox{\linewidth}{!}{%
\begin{tikzpicture}[x=1pt,y=1pt,inner sep=0pt,outer sep=0pt,
    every node/.style={font=\sffamily\fontsize{9.6}{11}\selectfont,text=NUSDeepBlue}]
  \path[use as bounding box] (0,0) rectangle (454,112);
  \newcommand{\scorebar}[4]{%
    \node[anchor=west] at (0,#1) {#2};
    \fill[#4] (114,#1-4.2) rectangle ++({620*#3},8.4);
    \node[anchor=west] at ({119+620*#3},#1) {\bfseries #3};}
  \scorebar{106}{\bfseries Claude Opus 5.5}{0.494}{NUSGold}
  \scorebar{ 91}{Claude Haiku 5.5}{0.455}{NUSBlue}
  \scorebar{ 76}{GLM 5.3 Flash}{0.415}{NUSBlue}
  \scorebar{ 61}{Claude Sonnet 5.5}{0.410}{NUSBlue}
  \scorebar{ 46}{DeepSeek V4.1 Flash}{0.315}{NUSBlue}
  \draw[NUSBlue!20,line width=.45pt] (0,33.5)--(454,33.5);
  \scorebar{ 21}{Static (Vulture $\geq 60$)}{0.167}{NUSBlue!27!black!48}
  \scorebar{  6}{Static (Vulture $=100$)}{0.147}{NUSBlue!27!black!48}
\end{tikzpicture}%
}
\end{tcolorbox}

%% file: figures/outcome-profiles.tex
\definecolor{Full}{HTML}{12665D}
\definecolor{Excess}{HTML}{A6D4C9}
\definecolor{Partial}{HTML}{496C8A}
\definecolor{Zero}{HTML}{E4EBF1}
\definecolor{Reject}{HTML}{EFBBA4}
\colorlet{Grid}{NUSBlue!21}
\resizebox{\linewidth}{!}{%
\begin{tikzpicture}[x=1pt,y=1pt,inner sep=0pt,outer sep=0pt,
  every node/.style={font=\sffamily\fontsize{9}{10}\selectfont,text=NUSDeepBlue},
  heading/.style={anchor=west,font=\bfseries\fontsize{11}{12}\selectfont,text=NUSBlue}]
\node[heading] at (0,179) {(a) Patch outcomes};
\node[anchor=east] at (268,179) {164 tasks per system};
\node[heading] at (285,179) {(b) Recall and full credit};
\draw[Grid] (0,169)--(268,169) (285,169)--(456,169);
\draw[Grid] (0,71)--(268,71);
\newcommand{\OutcomeRow}[7]{%
  \node[anchor=east] at (50,#1) {#2};
  \begin{scope}[shift={(55,#1)},x=1.29878pt]
  \foreach \start/\countval/\shadeval/\ink in
    {0/#3/Full/white,#3/#4/Excess/NUSDeepBlue,#3+#4/#5/Partial/white,%
     #3+#4+#5/#6/Zero/NUSDeepBlue,#3+#4+#5+#6/#7/Reject/NUSInk}{
    \filldraw[draw=white,line width=.38pt,fill=\shadeval]
       ({\start},-6.9) rectangle ({\start+\countval},6.9);
    \node[text=\ink] at ({\start+\countval/2},0)
       {\ifnum\countval<7 \fontsize{7.6}{8}\selectfont\fi\countval};
  }
  \end{scope}}
\OutcomeRow{157}{Opus}{16}{83}{34}{20}{11}
\OutcomeRow{139}{Haiku}{16}{76}{34}{22}{16}
\OutcomeRow{121}{GLM}{8}{77}{35}{17}{27}
\OutcomeRow{103}{Sonnet}{32}{23}{38}{59}{12}
\OutcomeRow{85}{DeepSeek}{4}{77}{23}{16}{44}
\OutcomeRow{57}{Vulture 60}{9}{5}{29}{94}{27}
\OutcomeRow{39}{Vulture 100}{8}{4}{24}{105}{23}
\foreach \xx/\yy/\tone/\labeltext in
 {0/18/Full/Full credit,79/18/Excess/Full recall + excess,192/18/Partial/Partial recall,
  0/4/Zero/Zero recall,79/4/Reject/Gate rejected}{
 \fill[\tone] (\xx,\yy) +(-0,-4) rectangle +(8,4);
 \node[anchor=west] at (\xx+12,\yy) {\labeltext};
}
\begin{scope}[shift={(300,29)}]
\node[anchor=west] at (0,129) {Full-credit tasks};
\fill[NUSPaleBlue] (114.293,0) rectangle (125.633,118);
\node[text=NUSBlue] at (120,129) {0.755--0.790};
\draw[NUSBlue!65] (114.293,119)--(114.293,122)--(125.633,122)--(125.633,119);
\foreach \y in {0,10,...,40}{
 \draw[Grid] (0,2.95*\y)--(145,2.95*\y);
 \node[anchor=east] at (-4,2.95*\y) {\y};
}
\foreach \x in {0.4,0.5,...,0.8}{
 \draw[NUSBlue!45] ({(\x-.4)*145/.45},0)--++(0,-3);
 \node at ({(\x-.4)*145/.45},-10) {\pgfmathprintnumber[fixed,precision=1]{\x}};
}
\node at (72.5,-25) {Mean recall};
\newcommand{\AgentPoint}[6]{%
  \coordinate (dot) at ({(#2-.4)*145/.45},2.95*#3);
  \draw[#6,thin] (dot)--++(#4,#5);
  \node[anchor=\ifnum#4<0 east\else west\fi,text=#6,inner xsep=2pt] at ([xshift=#4pt,yshift=#5pt]dot) {#1};
  \ifnum#3=32
    \filldraw[fill=#6,draw=white] (dot) ++(0,4.3)--++(4.3,-4.3)--++(-4.3,-4.3)--++(-4.3,4.3)--cycle;
  \else
    \filldraw[fill=#6,draw=white] (dot) circle (3pt);
  \fi}
\AgentPoint{\bfseries Sonnet}{.467216}{32}{8}{9}{Full}
\AgentPoint{Haiku}{.754703}{16}{-12}{8}{NUSBlue}
\AgentPoint{Opus}{.789895}{16}{6}{8}{NUSBlue}
\AgentPoint{GLM}{.775400}{8}{-10}{-1}{NUSBlue}
\AgentPoint{DeepSeek}{.789049}{4}{-10}{-5}{NUSBlue}
\end{scope}
\end{tikzpicture}%
}

%% file: figures/target-agreement.tex
\definecolor{Match}{HTML}{12665D}
\colorlet{Grid}{NUSBlue!23}
\resizebox{.90\linewidth}{!}{%
\begin{tikzpicture}[x=1pt,y=1pt,inner sep=0pt,outer sep=0pt,
 every node/.style={font=\sffamily\fontsize{9}{10}\selectfont,text=NUSDeepBlue},
 heading/.style={anchor=west,font=\bfseries\fontsize{10.6}{12}\selectfont,text=NUSBlue}]
\node[heading] at (0,111) {(a) Shared deletions in \texttt{voluptuous}};
\node[heading] at (222,111) {(b) Agreement at equal recall};
\foreach \x/\endx in {0/207,222/420}{
 \draw[Grid] (\x,101)--(\endx,101) (\x,81)--(\endx,81) (\x,0)--(\endx,0);
}
\node[anchor=west] at (0,91) {\bfseries Required target};
\node[font=\sffamily\fontsize{8.4}{9}\selectfont] at (136,91) {\bfseries Haiku (3/4)};
\node[font=\sffamily\fontsize{8.4}{9}\selectfont] at (187,91) {\bfseries GLM (3/4)};
\foreach \y/\itemtext in {71/{sys.version\_info >= (3,)},51/{sys.version\_info >= (3, 3)},31/{\_fix\_str()},11/{u()}}{
 \node[anchor=west,font=\ttfamily\fontsize{8.5}{9}\selectfont] at (0,\y) {\itemtext};
 \foreach \x in {136,187}{
  \ifnum\y=11
   \draw[NUSMuted,line width=.85pt] (\x-3,\y)--++(6,0);
  \else
   \draw[Match,line width=1.6pt,line join=round,line cap=round] (\x-3,\y)--++(2.3,-2.4)--++(4.2,5.1);
  \fi
 }
}
\node[anchor=west] at (222,91) {\bfseries 175 pairs, 39 tasks};
\node[anchor=east] at (375,91) {\bfseries Pairs};
\node[anchor=east] at (420,91) {\bfseries Share};
\draw[Grid] (288,16)--(288,76);
\foreach \y/\nameval/\numval/\shareval/\tone in
 {68/Identical/168/96.0/Match,46/Partial overlap/6/3.4/NUSBlue,24/Disjoint/1/0.6/NUSBlue}{
 \node[anchor=west] at (222,\y) {\nameval};
 \fill[\tone] (288,\y-5) rectangle ++({64*\numval/175},10);
 \node[anchor=east] at (375,\y) {\numval};
 \node[anchor=east,text=\tone] at (420,\y) {\ifnum\numval=168\bfseries\fi\shareval\%};
}
\node[anchor=west,text=NUSMuted,font=\sffamily\fontsize{8.3}{9}\selectfont] at (222,8)
 {Only GLM and DeepSeek on \texttt{rope} were disjoint.};
\end{tikzpicture}%
}